\documentclass{article}
\usepackage{iclr2027_conference,times}

\usepackage{amsmath,amsfonts,bm}

\def\eqref#1{equation~\ref{#1}}

\def\1{\bm{1}}

\DeclareMathAlphabet{\mathsfit}{\encodingdefault}{\sfdefault}{m}{sl}
\SetMathAlphabet{\mathsfit}{bold}{\encodingdefault}{\sfdefault}{bx}{n}

\usepackage{booktabs}
\usepackage{graphicx}
\usepackage{wrapfig}
\usepackage{algorithm}
\usepackage{algpseudocode}
\usepackage{amssymb}
\usepackage{hyperref}
\usepackage{url}
\usepackage{multirow}
\usepackage{colortbl}
\usepackage{xcolor}

\renewcommand{\encodingdefault}{OT1}
\fontencoding{OT1}\selectfont

\DeclareRobustCommand{\tinkercubetitlelogo}{%
  \raisebox{-0.18\height}{\includegraphics[height=1.55em]{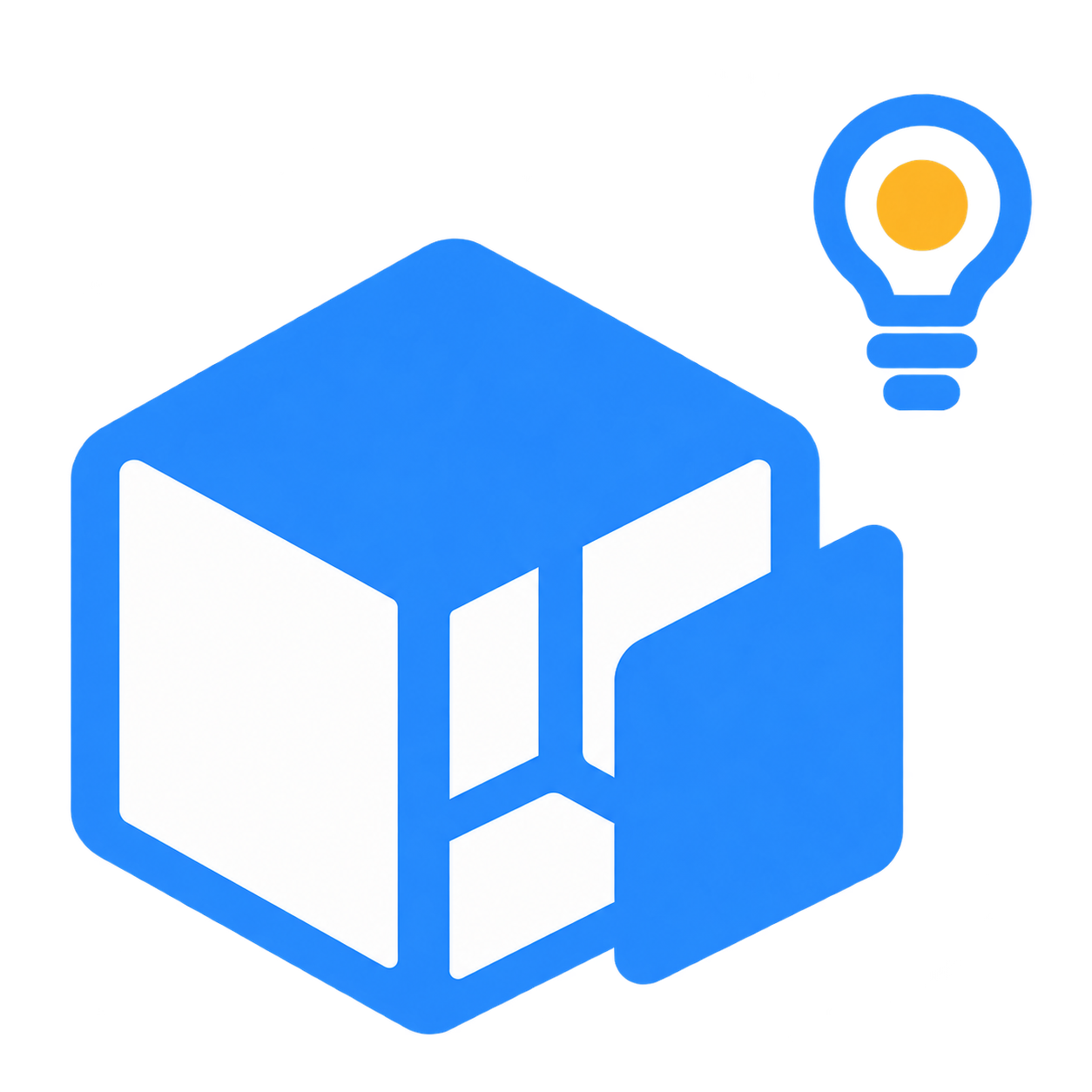}}%
}
\DeclareRobustCommand{\tinkercubesectionlogo}{%
  \raisebox{-0.18\height}{\includegraphics[height=1.55em]{figures/logo.png}}%
}

\title{\texorpdfstring{\tinkercubetitlelogo\hspace{0.18em}}{}Reason the Scene, Reconstruct the Space, Render the Unseen: TinkerCube for Spatial Intelligence}

\author{%
  Zijian Zhang\textsuperscript{1,2,3},
  Wenqing Tian\textsuperscript{1},
  Lihua Zhang\textsuperscript{3},
  Qiang Liu\textsuperscript{1},
  Liang Wang\textsuperscript{1}\\[5pt]
  \normalfont\normalsize\textsuperscript{1}New Laboratory of Pattern Recognition (NLPR), Institute of Automation,\\
  \normalfont\normalsize\hphantom{\textsuperscript{1}}Chinese Academy of Sciences (CASIA)\\[2pt]
  \normalfont\normalsize\textsuperscript{2}School of Advanced Interdisciplinary Sciences, University of Chinese Academy of Sciences\\[2pt]
  \normalfont\normalsize\raisebox{-2.41492pt}[8.37485pt][2.16492pt]{%
    \includegraphics[width=48.42955pt]{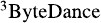}}%
}
\hypersetup{pdfauthor={Zijian Zhang, Wenqing Tian, Qiang Liu, Liang Wang}}

\iclrfinalcopy

\begin{document}

\maketitle

\begin{abstract}
Spatial reasoning, 3D reconstruction, and novel-view synthesis describe complementary aspects of the physical world, yet are typically isolated, limiting exchange between semantic and geometric evidence. We present TinkerCube, a coordinated multimodal model connecting spatial understanding, target-view geometry prediction, and controllable visual generation. TinkerCube augments a Mixture-of-Transformer-Experts backbone with a multi-view geometry pathway and role-specific interfaces that align 2D appearance, camera states, and cross-view structure in a shared context. Geometry-aware reasoning supplies explicit spatial evidence to the language expert; language-conditioned geometry converts motion and content instructions into target cameras, depths, and point maps; render-guided generation projects a reference-only point cloud into the target view to constrain completion. Three-stage training progressively aligns spatial tokens with language, learns motion-conditioned target geometry, and adapts coverage-aware view synthesis while preserving earlier capabilities. Across spatial question answering, depth prediction and camera control, point-map reconstruction, and novel-view synthesis, TinkerCube delivers consistent performance, with leading results on major spatial-reasoning benchmarks and strong view-synthesis performance on DL3DV and RealEstate10K. These results show that integrating semantic reasoning, 3D geometry, and visual generation through joint training and interaction effectively strengthens spatial intelligence.

\end{abstract}

\section{Introduction}
\label{sec:introduction}

\vspace{-3.5pt}


Spatial intelligence is emerging as an objective of multimodal learning. Spatial-perception benchmarks and spatially supervised vision--language models ask systems to infer distances, directions, correspondences, and cross-view relations from images rather than merely recognize content~\citep{chen2024spatialvlm,cai2025spatialbot,ji2025robobrain}. In parallel, geometry-centric models reconstruct depth, cameras, and point-based scene structure from reference views~\citep{wang2026pi,wang2025vggt}, while novel-view synthesis (NVS) renders how the scene should appear under a new camera~\citep{mildenhall2020nerf,kerbl20233dgs}. These lines of work emphasize complementary facets of the same underlying 3D world: spatial reasoning interprets its organization, whereas reconstruction and view synthesis recover and visualize that organization. The growing ability of multimodal models to accommodate both understanding and generation suggests a basis for making these capabilities mutually useful~\citep{deng2025bagel,zhao2025unified}.

Despite this progress, three gaps prevent existing systems from fully exploiting that complementarity. \textbf{Geometry-light reasoning.} Most spatial VLMs encode images with a generic 2D visual backbone and resolve questions primarily in a language-centric representation space; neither component explicitly preserves 3D structure or cross-view camera geometry, leaving projection-induced ambiguities to be recovered indirectly. \textbf{Rigid scene control.} Reconstruction pipelines typically derive static scene estimates from RGB observations and offer limited support for scene expansion; NVS systems additionally depend on precisely specified numerical camera trajectories, limiting semantic control over camera motion and target content. \textbf{Weak task coupling.} Existing integrations often introduce geometry as an auxiliary cue for one downstream task, or expose generation as an isolated output, without systematically organizing how semantic reasoning, 3D scene structure, and 3D-to-2D rendering can support one another. These gaps motivate a training and inference framework built around shared spatial representations and explicit, reusable geometric intermediates.

\begin{figure}[t]
\centering
\includegraphics[width=\linewidth,pagebox=cropbox]{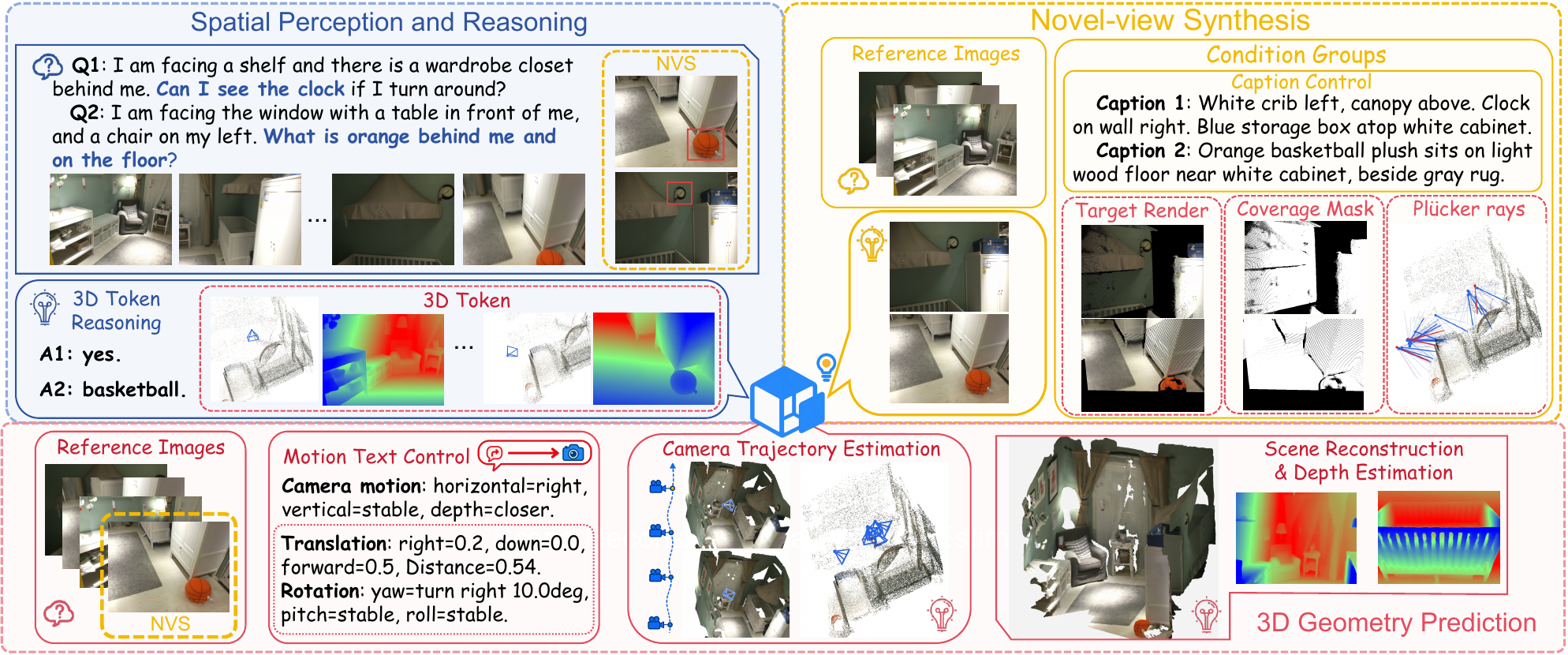}

\vspace{-5pt}

\caption{\textbf{TinkerCube's spatial capabilities.} Visual and 3D token fusion enables spatial question answering; language-conditioned geometry supports camera control, depth estimation, and point-cloud reconstruction; render-guided generation synthesizes novel views using text and reference images. Generated views enrich references for spatial reasoning and iterative scene reconstruction.}

\vspace{-15pt}

\label{fig:tinkercube-capabilities}
\end{figure}

These limitations reveal complementary roles for reasoning, reconstruction, and generation at the task and representation levels. Because they operate in the same physical space, global, cross-view-consistent geometry can ground spatial reasoning, while semantic reasoning can translate language-specified motion and content into camera and generation conditions. Aligning vision, geometry, and language in a shared context strengthens 3D-aware reasoning while enabling flexible semantic control without precise parameter inputs. Motivated by this complementarity, we introduce \textbf{TinkerCube}, a unified model for spatial understanding, 3D geometric modeling, and controllable novel-view generation. In Fig.~\ref{fig:tinkercube-capabilities}, TinkerCube combines a Mixture-of-Transformer-Experts backbone for semantic reasoning and image generation with a spatial geometry module that extracts cross-view camera, depth, and scene-structure features, projecting 2D visual features and 3D spatial tokens into a shared representation space. In spatial VQA, the reasoning expert jointly analyzes appearance, camera relations, and multi-view geometry. For 3D scene modeling, language representations of motion and target content interact with reference-scene features through learnable target tokens to predict the target camera, depth, and point map, from which an explicit point cloud can be constructed. For NVS, a predicted pose or an externally supplied trajectory defines the target view; the reference point cloud is rendered into that view, after which the generation expert, jointly conditioned on the rendered result, coverage mask, Pl\"ucker rays, text, and reference appearance, performs generative rendering of the target scene image. A three-stage optimization progressively aligns geometric tokens with multimodal reasoning, learns language-conditioned target geometry, and adapts coverage-aware view generation. This design establishes a directed form of cooperation rather than merely placing multiple task modules side by side: spatial representations ground reasoning, semantic states condition geometric prediction, and reconstructed geometry constrains visual generation.


We evaluate TinkerCube across spatial question answering, depth prediction and camera control, point-map reconstruction, and NVS against general-purpose multimodal models and task-specific systems. It achieves leading results on major spatial-reasoning and NVS evaluations while remaining highly competitive across geometric reconstruction tasks. These results show that a single coordinated system can sustain strong reasoning, reconstruction, and generation performance rather than improving one task at the expense of others. Our work makes the following contributions:


\begin{itemize}
    \item \textbf{Unified spatial framework.} TinkerCube integrates spatial understanding, 3D scene modeling, and controllable novel-view generation through coordinated multimodal interactions.
    \item \textbf{3D-informed multimodal reasoning.} Scene structure and camera information strengthen vision--language reasoning about spatial relations, multi-view evidence, and 3D layouts.
    \item \textbf{Language-directed generation.} Natural-language motion and content instructions jointly guide geometric prediction, viewpoint transformation, and novel-view generation.
\end{itemize}

\section{Related Work}
\label{sec:related-work}

\paragraph{Spatial Reasoning and Geometry Awareness.}
Spatial reasoning research strengthens vision--language models along several complementary directions. Data-centric methods construct spatial instruction corpora and use staged supervision or reinforcement learning to progress from localization to relational inference~\citep{li2026spatialladder,wu2025spatialmllm,zhang2025spar}. Geometry-aware models introduce structural features, camera tokens, or reconstruction-aligned objectives~\citep{wu2025spatialmllm,fan2026vlm3r}. More recent spatial systems couple understanding with reconstruction or generation: geometry-grounded VLMs align 3D predictions with linguistic outputs~\citep{fan2026vlm3r,hu2026g2vlm}, while generative reasoners use drawings, imagined views, or native multimodal generation to preserve spatial states~\citep{wu2025vilasr,li2026spatialimaginer,quan2026spargen}. However, these approaches largely treat spatial question answering as the endpoint or optimize only one direction of transfer; the inferred structure is rarely exposed as a reusable interface for camera, depth, point-map prediction, and view synthesis.

\paragraph{3D Reconstruction and View Generation.}
3D scene modeling spans monocular geometry, multi-view reconstruction, and generative view synthesis. Generalist geometry models recover metric depth or point maps from single or variable-view inputs~\citep{wang2025moge2,lin2026depthanything3}, whereas feed-forward multi-view transformers jointly estimate cameras, depth, and dense scene structure~\citep{wang2024dust3r,wang2025vggt}. NVS methods condition image or video generators on rendered point clouds, persistent 3D caches, and prescribed camera trajectories, combining geometric projection with learned completion~\citep{yu2024viewcrafter,ren2025gen3c}. Despite these advances, reconstruction and generation systems remain largely dependent on visual observations and numerical camera inputs, with limited semantic reasoning over desired motion and content. This leaves language instructions insufficiently connected to target-camera control, dense reconstruction, and controllable NVS.

\section{Method of TinkerCube~\texorpdfstring{\tinkercubesectionlogo}{}}

\label{sec:method}

TinkerCube supports spatial reasoning, target-view geometry prediction, and novel-view synthesis. It comprises three functional modules. The \textbf{\emph{Geometry-Aware Reasoner} (GAR)} aligns 2D appearance features with 3D spatial tokens. \textbf{\emph{Language-Conditioned Geometry} (LCG)} realizes a motion instruction $m_t$ as a target camera and predicts dense geometry conditioned on reference observations and a target description $c_t$. The \textbf{\emph{Render-Guided Generator} (RGG)} projects reference geometry into the target view and renders the scene image under semantic and appearance conditions. The modules collaborate through language hidden states, camera parameters, and point clouds.

\subsection{Model Architecture}
\label{sec:architecture}

\begin{figure}[t]
\centering
\includegraphics[width=\linewidth,pagebox=cropbox]{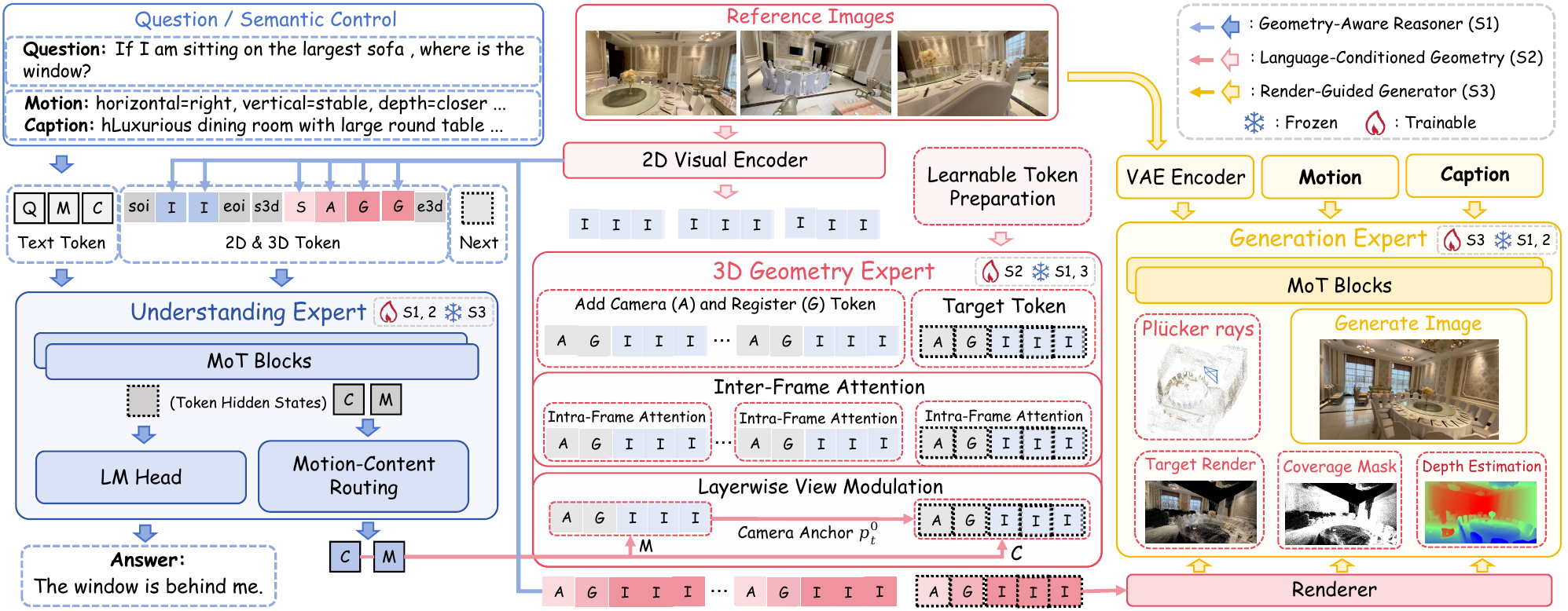}
\caption{\textbf{TinkerCube architecture.} GAR (S1) combines spatial tokens from the geometry expert with visual tokens for spatial question answering by the understanding expert. LCG (S2) routes motion and caption hidden states into the geometry expert, where camera anchoring and layerwise modulation guide interactions between reference and learnable target tokens to predict cameras and depth; back-projection yields point maps. RGG (S3) renders reference geometry at the predicted viewpoint, then conditions the generation expert on rendered views, coverage masks, camera rays, reference appearance, and semantic context to synthesize novel views.}
\label{fig:tinkercube-architecture}
\end{figure}

As shown in Fig.~\ref{fig:tinkercube-architecture}, TinkerCube adopts a Mixture-of-Transformer-Experts (MoT) multimodal backbone. Understanding and generation tokens share the attention topology and contextual sequence. The understanding expert $\mathcal U$ jointly reasons over text, 2D visual tokens, and spatial tokens to generate text, while the generation expert $\mathcal G$ predicts a continuous velocity field in image latent space. The backbone further contains a 2D visual encoder $\mathcal F_v$ and an image latent encoder--decoder pair $(\mathcal E,\mathcal D)$. For spatial tasks, we introduce a multi-view spatial encoder $\mathcal F_s$ and a point-cloud renderer $\mathcal R$. $\mathcal F_s$ uses $16\times16$ patch embeddings and prepends one camera token and 16 register tokens to the patch tokens of each view:
$
\mathbf X_i^{0}=
[\,\mathbf x_i^{\mathrm{cam}};
\mathbf X_i^{\mathrm{reg}};
\mathbf X_i^{\mathrm{patch}}\,].
$
A multi-layer Transformer aggregates information across views. A camera head predicts $\mathbf p_i=(\mathbf t_i,\mathbf q_i,\mathbf f_i)\in\mathbb R^9$, where $\mathbf t_i$, $\mathbf q_i$, and $\mathbf f_i=(f_i^h,f_i^w)$ encode translation, quaternion rotation, and vertical/horizontal fields of view; a dense head estimates depth and confidence from patch features. $\mathcal F_s$ thereby provides camera states, cross-view memory, and dense structure, enabling multimodal fusion and interactive reasoning through a common token sequence and geometric intermediates.


\textbf{Geometry-Aware Reasoner. }GAR augments visual-language reasoning with cross-view-consistent 3D evidence. For a reference image $I_i$, the 2D path extracts patch features with $\mathcal F_v$ and maps them to the backbone using projector $C_v$. In parallel, $\mathcal F_s$ jointly encodes all views of the same scene:
\begin{equation}
\begin{aligned}
\mathbf V_i
=C_v\!\left(\mathcal F_v(I_i)\right)
\in\mathbb R^{P_i\times d}, \quad
\left\{\mathbf g_i^{\mathrm{sc}},\mathbf g_i^{\mathrm{cam}},
\mathbf G_i^{\mathrm{reg}}\right\}_{i=1}^{N}
=\mathcal F_s\!\left(I_1,\ldots,I_N\right).
\end{aligned}
\label{eq:gar-dual-path}
\end{equation}
Here, $P_i$ is the number of 2D patches. $\mathbf V_i$ preserves object identity, texture, and local 2D position; $\mathbf g_i^{\mathrm{cam}}$ represents the global camera state; $\mathbf G_i^{\mathrm{reg}}$ contains 16 register tokens after cross-view interaction; and $\mathbf g_i^{\mathrm{sc}}$ is a scene-level summary. Together, these features encode both per-view content and shared multi-view structure.

We introduce \emph{Role-Aware Spatial Projection} to inject scene, camera, and register representations into the reasoning space:
$\mathbf S_i=C_{\mathrm{sc}}(\mathbf g_i^{\mathrm{sc}}), 
\mathbf A_i=C_{\mathrm{cam}}(\mathbf g_i^{\mathrm{cam}}),
\bar{\mathbf G}_i=C_{\mathrm{reg}}(\mathbf G_i^{\mathrm{reg}})$.
The three projectors map scene, camera, and register representations into the reasoning space while preserving their distinct roles. Their outputs form a \emph{Spatial View Block}, which places the 2D appearance and 3D evidence of the same image in adjacent but distinguishable token segments:
\begin{equation}
\mathbf B_i=
[\,e_{\mathrm{soi}};\mathbf V_i;e_{\mathrm{eoi}};
e_{\mathrm{s3d}};\mathbf S_i;\mathbf A_i;
\bar{\mathbf G}_i;e_{\mathrm{e3d}}\,].
\label{eq:spatial-view-block}
\end{equation}
$e_{\mathrm{soi}}/e_{\mathrm{eoi}}$ and $e_{\mathrm{s3d}}/e_{\mathrm{e3d}}$ mark the boundaries of the 2D image and spatial segments, respectively. Boundary, patch, and spatial tokens from the same view share its 2D positional encoding, while block order retains the view order. Given textual context $x$, the understanding expert produces
\begin{equation}
\mathbf H^u=
\mathcal U\!\left(
[\mathbf B_1;\ldots;\mathbf B_N;x]
\right),
\label{eq:gar-context}
\end{equation}
where $\mathbf H^u$ denotes the unified contextual states. This design lets 2D tokens identify scene content, while camera and register tokens provide structural evidence for cross-view correspondence, enabling question-adaptive interaction among object semantics, camera relations, and multi-view structure.


\textbf{Language-Conditioned Geometry. }
Given ordered reference views $\mathcal I_r=\{I_i\}_{i=1}^{N}$, motion text $m_t$, and target description $c_t$, LCG interprets the intended viewpoint change and uses reference-scene context to resolve unspecified viewing degrees of freedom. It then realizes the target camera and jointly predicts target-view depth and a point map. To learn and predict this frame, we introduce \emph{Learnable Target-View Tokens} in $\mathcal F_s$:
$\mathbf T_t^0=
[\,\mathbf q_t^{\mathrm{cam}};
\mathbf Q_t^{\mathrm{reg}};
\mathbf Q_t^{\mathrm{patch}}\,]$.
The sequence contains one target camera token, 16 target register tokens, and target patch tokens on a regular 2D grid. The camera and register tokens respectively capture viewpoint and global information, while the patch tokens are interpolated to different resolutions. Together, they learn a target representation from the reference structure and language conditions.

Let $\mathcal M$ and $\mathcal C$ index the motion and caption spans in the unified sequence. \emph{Motion--Content Routing} extracts two conditions from $\mathbf H^u$:
\begin{equation}
\mathbf Q_m=\operatorname{Pool}_{K}(\mathbf H^u[\mathcal M]),
\quad
\mathbf Q_c=C_c\!\left(
\operatorname{Pool}_{K}(\mathbf H^u[\mathcal C])\right),
\label{eq:motion-content-routing}
\end{equation}
where $K=32$ is the fixed number of condition tokens and $C_c$ is the content projector. $\mathbf Q_m$ encodes translation, rotation, and field-of-view changes, whereas $\mathbf Q_c$ describes the target content. The camera, register, and pooled patch tokens of the reference views form reference memory $\mathbf M_r$. A motion projector $C_m$ maps $\mathbf Q_m$ to the pose space and combines it with $\mathbf M_r$ to predict a base camera anchor:
\begin{equation}
\mathbf p_t^0=
\mathcal P_{\mathrm{anchor}}
\!\left(C_m(\mathbf Q_m),\mathbf M_r\right),
\quad
\mathbf p=(\mathbf t,\mathbf q,\mathbf f)\in\mathbb R^9,
\quad \mathbf f=(f^h,f^w).
\label{eq:camera-anchor}
\end{equation}
$\mathcal P_{\mathrm{anchor}}$ is a three-layer pose decoder that cross-attends the motion queries to reference memory, providing a preliminary parse of the target camera pose. The resulting anchor specifies an initial position, orientation, and field of view, and is converted to camera center $\mathbf o_t^0$, rotation matrix $\mathbf R_t^0$, and field of view $\mathbf f_t^0$. A \emph{Pose--Ray Encoder} maps these quantities to global pose tokens $\mathbf Q_p$ and patch-wise Pl\"ucker ray tokens $\mathbf Q_{\rho}$:
\begin{equation}
\begin{aligned}
\mathbf Q_p
=C_p\!\left(\operatorname{Fourier}
([\mathbf o_t^0;\operatorname{vec}(\mathbf R_t^0);
\log\mathbf f_t^0])\right), \quad
\mathbf Q_{\rho,j}
=C_\rho^s\!\left(\operatorname{Fourier}
([\mathbf d_j;\mathbf o_t^0\!\times\!\mathbf d_j])\right).
\end{aligned}
\label{eq:pose-ray-encoder}
\end{equation}
Here, $\mathbf d_j$ is the ray direction of target patch $j$, $\mathbf Q_p$ constrains the global viewpoint, $\mathbf Q_{\rho,j}$ represents the corresponding local viewing direction, and $\mathbf Q_\rho=\{\mathbf Q_{\rho,j}\}_j$. The spatial encoder is a multi-layer Transformer. Across layers, the learnable target tokens first absorb reference structure from observed reference tokens through within-view and cross-view attention. At selected layers, we apply \emph{Layerwise View Modulation}, whose cross-attention injects motion, caption, pose, and ray conditions into the learnable target tokens across successive depths:
\begin{equation}
\mathbf T_t=
\Phi_{\mathrm{target}}
\!\left(\mathbf T_t^0,\mathcal I_r
\mid\mathbf Q_c,\mathbf Q_p,\mathbf Q_\rho\right).
\label{eq:target-view-modulation}
\end{equation}
The target camera and register tokens emphasize $\mathbf Q_p$, while target patch token $j$ integrates $\mathbf Q_c$, $\mathbf Q_p$, and $\mathbf Q_{\rho,j}$. Repeated injection provides fine-grained modulation of target content, global viewpoint, and local viewing direction, updating $\mathbf T_t^0$ into $\mathbf T_t$ to represent the target observation pose and its spatial structure. Finally, a \emph{Target Structure Decoder} lets the learnable target tokens further retrieve reference and condition memory. Its camera branch predicts bounded residuals in camera-center, axis--angle, and log-field-of-view spaces to refine the base anchor. Its dense branch fuses multi-level target patch tokens with $\mathbf Q_c$ to estimate depth and uses reprojection to the references to correct local structure. The target point map is derived from the final camera and depth rather than an independent prediction head:
\begin{equation}
\begin{aligned}
\hat{\mathbf p}_t
=\mathbf p_t^0\oplus
\mathcal H_{\mathrm{cam}}(\mathbf T_t,\mathbf M_r), \quad
\hat D_t
=\mathcal H_{\mathrm{depth}}
(\mathbf T_t,\mathbf M_r,\hat{\mathbf p}_t,\mathbf Q_c), \quad
\hat P_t(u)
=\pi_{\hat{\mathbf p}_t}^{-1}
\!\left(u,\hat D_t(u)\right).
\end{aligned}
\label{eq:target-structure-decoder}
\end{equation}
Here, $u$ denotes a target pixel, $\oplus$ is a residual update in camera-parameter space, and $\pi_{\mathbf p}^{-1}$ denotes back-projection under camera $\mathbf p$. Motion provides the initial camera cue, the caption supplies content semantics, and the layerwise-refined target tokens are decoded into a coordinate-consistent camera, depth map, and point map.


\textbf{Render-Guided Generator. }
RGG uses geometric projection under predicted poses to provide a spatial scaffold for novel-view generation. It constructs a colored point cloud $\mathcal P_r$ from the reference images and their predicted cameras and depths, and renders it into the target view:
\begin{equation}
\mathcal P_r=
\operatorname{Fuse}_{i=1}^{N}
\pi_{\mathbf p_i}^{-1}(I_i,D_i),
\qquad
(\widetilde I_t,M_t)=
\mathcal R(\mathcal P_r,\hat{\mathbf p}_t).
\label{eq:reference-rendering}
\end{equation}
$\pi_{\mathbf p_i}^{-1}(I_i,D_i)$ denotes colored back-projection under camera $\mathbf p_i$. The rendered image $\widetilde I_t$ carries the reference-supported target structure, while coverage map $M_t$ marks valid projections. The point cloud is also re-rendered into selected reference cameras to form a \emph{Reference Render Cache} $(I_i,\widetilde I_i,M_i)$, which captures the correspondence between real appearance and rendering degradation. RGG then organizes its controls into semantic, visual, and spatial condition groups:
\begin{equation}
\mathcal C_t=
\left\{
\mathcal C_{\mathrm{sem}},
\mathcal C_{\mathrm{vis}},
\mathcal C_{\mathrm{spatial}}
\right\}.
\label{eq:rgg-condition-groups}
\end{equation}
$\mathcal C_{\mathrm{sem}}$ is the GAR context of the references, motion, and caption. $\mathcal C_{\mathrm{vis}}$ uses a frozen VAE to encode the real references, reference re-renderings, and target rendering as \emph{Dual-Latent Conditioning}. $\mathcal C_{\mathrm{spatial}}$ contains reference and target Pl\"ucker rays together with \emph{Local Coverage Encoding}, which summarizes each coverage map into token-aligned support codes. These conditions respectively preserve scene semantics and appearance, specify viewing directions, and distinguish reliable projections from regions requiring generative rendering. Conditioned on $\mathcal C_t$, the generation expert predicts the latent flow from initial noise $\mathbf z_1$, and the VAE decoder produces the target image:
$\hat I_t=\mathcal D\!\left(
\operatorname{Flow}_{\mathcal G}
(\mathbf z_1\mid\mathcal C_t)\right)$.
The rendered view anchors observable geometry, while the semantic, appearance, ray, and coverage controls guide artifact correction and scene rendering beyond the projected support. Task-specific inference reuses these pathways for reasoning, geometry, and NVS.

\subsection{Training Pipeline}
\label{sec:training}

TinkerCube is trained in three progressive stages. Stage 1 aligns spatial tokens with the language reasoning space. Stage 2 preserves the learned understanding capability while learning the target camera and dense structure. Stage 3 trains novel-view generation from reference point-cloud renderings. Across stages, spatial tokens, camera estimates, and point clouds carry forward capabilities learned earlier.


\textbf{Stage 1: Spatial--Language Alignment. }Stage 1 uses spatial visual-question-answering data in single-image, multi-image, and video formats, covering object attributes, spatial relations, referring expressions, camera motion, depth relations, and cross-view reasoning. Each sample is represented as
$\mathcal X^{(1)}=
(\{I_i\}_{i=1}^{N},x^{\mathrm{human}},y^{\mathrm{assistant}})$,
where $x^{\mathrm{human}}$ and $y^{\mathrm{assistant}}$ are the question and supervised answer. Each image yields both 2D visual tokens and spatial tokens. GAR places these tokens and the question in the language context, after which the understanding expert generates the answer using camera relations, depth cues, and cross-view structure. Autoregressive cross-entropy is applied to answer tokens:
\begin{equation}
\mathcal L_{\mathrm{S1}}=
-\sum_j
\log p_{\mathcal U}\!\left(
y_j\mid y_{<j},\{I_i\},x^{\mathrm{human}}
\right).
\end{equation}
Here, $j$ indexes answer positions. This stage jointly updates the understanding expert and role-aware spatial projectors, aligning spatial tokens with the reasoning space while adapting the language layers to geometric evidence.


\textbf{Stage 2: Target-View Structure Learning. }
Stage 2 trains LCG to predict a target camera and dense structure from reference images, a motion description, and target semantics. We sample several reference frames and one target frame from a scene to form
\begin{equation}
\mathcal X^{(2)}=
(\{I_i\}_{i=1}^{N},m_t,c_t;
I_t,\mathbf p_t^*,D_t^*).
\label{eq:stage2-sample}
\end{equation}
The semicolon separates the conditioning inputs from the target frame and supervisory geometry. Given $\mathcal I_r=\{I_i\}_{i=1}^{N}$, $m_t$, and $c_t$, LCG predicts
\begin{equation}
(\hat{\mathbf p}_t,\hat D_t,\hat P_t)
=\Phi_{\mathrm{LCG}}(\mathcal I_r,m_t,c_t).
\label{eq:stage2-prediction}
\end{equation}

Supervision covers the camera, dense structure, and cross-view projection. $\mathcal L_{\mathrm{pose}}$ constrains position, rotation, and field of view; $\mathcal L_{\mathrm{struct}}$ constrains depth, point maps, and surface orientation, with $P_t^*(u)=\pi_{\mathbf p_t^*}^{-1}(u,D_t^*(u))$; and $\mathcal L_{\mathrm{view}}$ imposes observational consistency through reprojection. The combined objective is
\begin{equation}
\resizebox{0.93\linewidth}{!}{$\displaystyle
\mathcal L_{\mathrm{S2}}=
\lambda_{\mathrm{pose}}
\underbrace{\big[
\ell_1(\hat{\mathbf t}_t,\mathbf t_t^*)
+d_R(\hat{\mathbf R}_t,\mathbf R_t^*)
+\ell_1(\hat{\mathbf f}_t,\mathbf f_t^*)
\big]}_{\mathcal L_{\mathrm{pose}}\;(\text{camera})}
+\lambda_{\mathrm{view}}
\underbrace{\sum_{i=1}^{N}
\ell_{\mathrm{proj}}(\hat P_t;D_i^*,\mathbf p_i^*)}
_{\mathcal L_{\mathrm{view}}\;(\text{cross-view})}
+\lambda_{\mathrm{struct}}
\underbrace{\big[
\ell_1(\hat D_t,D_t^*)
+\ell_1(\hat P_t,P_t^*)
+\ell_{\mathrm{normal}}(\hat P_t,P_t^*)
\big]}_{\mathcal L_{\mathrm{struct}}\;(\text{dense structure})}.
$}
\label{eq:stage2-loss}
\end{equation}
Here, $\hat{\mathbf t}_t$, $\hat{\mathbf R}_t$, and $\hat{\mathbf f}_t$ denote predicted translation, rotation, and fields of view; $d_R$ is the rotation distance, and $\lambda$ controls each loss group's weight. $D_i^*$ and $\mathbf p_i^*$ are reference depth and camera annotations. The $\ell_1$ terms average valid residuals, the normal loss supervises local surface orientation, and $\ell_{\mathrm{proj}}$ uses valid, in-frame, depth-consistent projections. Together, these terms couple camera accuracy, surface structure, and cross-view agreement. Optimization first adapts the understanding expert, target tokens, and conditioning interfaces, then includes the spatial encoder and prediction heads.

\textbf{Stage 3: Coverage-Aware Novel-View Generation. }
Stage 3 uses ordered multi-view samples
$\mathcal X^{(3)}=(\mathcal I_r,m_t,c_t;I_t)$, 
where the reference views, motion, and caption form the conditions, and $I_t$ provides target supervision. LCG predicts the target pose used for rendering, rays, and coverage; predicted reference geometry supplies the point cloud. The semantic, visual, and spatial controls follow $\mathcal C_t$ in Equation~\ref{eq:rgg-condition-groups}. Training uses flow matching. Let $\mathbf z_0=\mathcal E(I_t)$ be the target latent, and sample $\boldsymbol\epsilon\sim\mathcal N(\mathbf 0,\mathbf I)$ and time $\tau$. The interpolated latent and target velocity are
$\mathbf z_\tau=(1-\tau)\mathbf z_0
+\tau\boldsymbol\epsilon,
\quad
\mathbf v^*=\boldsymbol\epsilon-\mathbf z_0$. 
The flow-matching objective supervises target generation tokens under $\mathcal C_t$:
\begin{equation}
\mathcal L_{\mathrm{S3}}=
\mathbb E\!\left[
\left\|
\mathbf v_{\mathcal G}(\mathbf z_\tau\mid\mathcal C_t,\tau)
-\mathbf v^*
\right\|_2^2
\right].
\label{eq:stage3-loss}
\end{equation}
The expectation is taken over training samples, $\tau$, and $\boldsymbol\epsilon$, encouraging the generation expert to follow the target latent trajectory under the rendering and multimodal controls.

\section{Experiments}
\label{sec:experiments}


\begin{table}[t]
\centering
\vspace{-8pt}
\caption{Evaluation of image- and video-based spatial reasoning capabilities. Results are reported as accuracy (\%), with ViewSpatial further separated by relation type.}
\label{tab:spatial-image-results}
\scriptsize
\resizebox{\textwidth}{!}{%
\begin{tabular}{lccccccccc}
\toprule
\multirow[c]{2}{*}{\raisebox{-2.5pt}[0pt][0pt]{Model}}
& \multirow[c]{2}{*}{\raisebox{-2.5pt}[0pt][0pt]{BLINK $\uparrow$}}
& \multirow[c]{2}{*}{\raisebox{-2.5pt}[0pt][0pt]{SPAR $\uparrow$}}
& \multicolumn{6}{c}{ViewSpatial}
& \multirow[c]{2}{*}{\raisebox{-2.5pt}[0pt][0pt]{VSI-Bench $\uparrow$}} \\
\cmidrule(lr){4-9}
& &
& Overall $\uparrow$
& Cam. Rel. $\uparrow$
& Cam.--Obj. $\uparrow$
& Person--Obj. $\uparrow$
& Person Rel. $\uparrow$
& Person SSRD $\uparrow$
& \\
\midrule

\multicolumn{10}{l}{\emph{General VLMs}} \\
Cambrian-S
& 37.9 & 37.9 & 41.3 & 50.4 & 22.7 & 45.0 & 38.8 & 41.9 & 57.3 \\
MiniCPM-V-4.5
& 54.1 & 36.0 & 39.0 & -- & -- & -- & -- & -- & 34.1 \\
Qwen2.5-VL-32B
& \textbf{78.7} & 33.1 & 36.9 & 57.7 & 31.5 & 56.9 & 39.1 & 28.8 & 37.0 \\
Qwen3-VL-8B-Instruct
& 66.7 & 39.6 & 42.2 & 54.2 & 29.7 & 47.3 & 40.3 & 31.1 & 57.9 \\
GPT-5.2
& 68.0 & 41.5 & 45.6 & 60.2 & 27.9 & 41.0 & 48.5 & 40.1 & 54.5 \\
Gemini-3-Pro-Preview
& \underline{76.0}
& 43.1
& \underline{50.4}
& \underline{61.9}
& 31.6
& 41.1
& \textbf{74.4}
& 38.9
& 52.5 \\

\midrule
\multicolumn{10}{l}{\emph{Spatially Specialized Models}} \\
MindCube
& 35.1 & 51.0 & 24.1 & 30.9 & 22.1 & 23.7 & 22.4 & 16.9 & 17.2 \\
ViLaSR
& 51.4 & 35.0 & 35.7 & 46.8 & 25.3 & 39.1 & 32.7 & 26.6 & 44.6 \\
Spatial-MLLM
& 40.5 & 35.1 & 43.6 & 35.0 & 23.4 & 40.4 & 40.4 & 34.6 & 48.4 \\
SpaceR
& 49.6 & 37.6 & 37.3 & 43.2 & 28.9 & 37.5 & 34.1 & 30.2 & 45.6 \\
SpatialLadder
& 43.0 & 34.4 & 44.2 & 46.2 & 25.7 & 56.2 & 31.9 & 33.6 & 44.9 \\
VST
& 58.8
& 48.9
& 42.4
& 46.9
& 35.4
& \textbf{70.3}
& 52.6
& \textbf{62.8}
& 57.9 \\

\midrule
\multicolumn{10}{l}{\emph{Multi-capability Models}} \\
BAGEL & 62.5 & 39.3 & 42.0 & -- & -- & -- & -- & -- & 26.7 \\
G$^2$VLM
& 23.5 & 41.7 & 16.9 & 2.1 & 30.2 & 27.3 & 31.5 & 8.0 & -- \\
UniUGG
& 44.4 & 47.2 & -- & -- & -- & -- & -- & -- & 40.1 \\
VLM-3R
& 52.3 & 42.4 & 40.5 & -- & -- & -- & -- & -- & \underline{60.9} \\
Omni-View
& 56.2 & \underline{59.8} & 47.9 & 53.7 & \underline{39.5} & 52.7 & 45.5 & 43.4 & 55.3 \\
\rowcolor[gray]{0.93}
\textbf{TinkerCube}
& 70.8
& \textbf{65.6}
& \textbf{56.2}
& \textbf{62.7}
& \textbf{53.2}
& \underline{62.5}
& \underline{53.6}
& \underline{45.1}
& \textbf{61.4} \\
\bottomrule
\end{tabular}%
}
\vspace{-12pt}
\end{table}

\vspace{-3.5pt}
\subsection{Experimental Setup}
\vspace{-3.5pt}

\paragraph{Training data and details.}
Stage~1 uses approximately 11.02M image, multi-image, and video instruction records, including 3D-GRAND~\citep{yang20253dgrandmillionscaledataset3dllms}, Grounded 3D-LLM~\citep{chen2024grounded}, Multi3DRefer~\citep{zhang2023multi3drefer}, HoliSpatial~\citep{gao2026holi}, and SPAR-7M-RGBD~\citep{zhang2025spar}. Each record pairs 1--32 ordered frames with an instruction and response, covering scene QA, grounding, spatial relations, camera motion, RGB-D reasoning, and multi-view understanding. Stages~2--3 equally sample approximately 88.7K entries from ScanNet~\citep{dai2017scannet}, ScanNet++~\citep{yeshwanth2023scannetpp}, DL3DV~\citep{ling2024dl3dv}, RealEstate10K~\citep{zhou2018stereomagnification}, and ARKitScenes~\citep{baruch2021arkitscenes}. Stage~2 selects 3--16 references and one target under local, uniform, and wide-baseline strategies; Stage~3 samples 1--32 overlap-connected references while favoring larger valid motions. We initialize TinkerCube from previous work~\citep{deng2025bagel,wang2026vggt}. 


\vspace{-8pt}

\paragraph{Benchmarks and evaluation protocol.}
Spatial reasoning uses BLINK~\citep{fu2024blink}, SPAR-Bench~\citep{zhang2025spar}, ViewSpatial-Bench~\citep{li2025viewspatial}, VSI-Bench~\citep{yang2025vsi}, ScanQA~\citep{azuma2022scanqa}, and SQA3D~\citep{ma2022sqa3d}; accuracy/EM assess correctness, and BLEU-4/CIDEr assess answers. MPI Sintel~\citep{butler2012sintel}, NYU Depth V2~\citep{silberman2012nyu}, 7-Scenes~\citep{shotton2013seven}, and ETH3D~\citep{schops2017eth3d} assess target geometry. DL3DV~\citep{ling2024dl3dv} and RealEstate10K~\citep{zhou2018stereomagnification} assess NVS fidelity.

\vspace{-8pt}

\paragraph{Baselines.}
Spatial reasoning compares BAGEL~\citep{deng2025bagel}, general VLMs (Cambrian-S-7B~\citep{yang2026cambrian}, Gemini-3-Pro-Preview~\citep{team2023gemini}, GPT-5.2~\citep{openai2025gpt5}, GPT-4o~\citep{openai2024gpt4o}, Qwen2.5-VL-32B~\citep{bai2025qwen25vl}, Qwen3-VL-8B, Qwen3-VL-8B-Instruct~\citep{bai2025qwen3}, and MiniCPM-V-4.5-7B~\citep{yu2026minicpm}), spatial models (MindCube-3B~\citep{yin2025spatial}, Spatial-MLLM-4B~\citep{wu2025spatialmllm}, SpatialLadder-3B~\citep{li2026spatialladder}, ViLaSR-7B~\citep{wu2025vilasr}, VST-7B-RL~\citep{yang2025visual}, SpaceR-7B~\citep{ouyang2025spacer}, UniUGG~\citep{xu2026uniugg}, Omni-View~\citep{hu2026omni} and VLM-3R-7B~\citep{fan2026vlm3r}). Open-ended 3D QA further compares GeoVR-2B~\citep{wang2026learning}, Video-3D LLM~\citep{zheng2025video}, Chat-Scene~\citep{huang2024chat}, GPT4Scene-HDM~\citep{qi2026gpt4scene} (Qwen2-VL-7B), LEO-VL~\citep{huang2025leo}, Text-Scene~\citep{li2025text}, BridgeQA~\citep{mo2024bridging}, Reg3D~\citep{zheng2026reg3d}, and SpaR3D-MoE~\citep{feng2026spar3d}. Geometry baselines comprise CUT3R~\citep{wang2025continuous}, DUSt3R/DUSt3R-GA~\citep{wang2024dust3r}, Fast3R~\citep{yang2025fast3r}, FLARE~\citep{zhang2025flare}, MASt3R~\citep{leroy2024grounding}, Metric3D~v2~\citep{hu2024metric3d}, MonST3R~\citep{zhang2025monst3r}, $\pi^3$~\citep{wang2026pi}, Point3R~\citep{wu2026point3r}, Spann3R~\citep{wang20253d}, MapAnything~\citep{keetha2026mapanything}, MegaSaM~\citep{li2025megasam}, VGGT~\citep{wang2025vggt}, Stream3R~\citep{lan2026stream3r}, StreamVGGT~\citep{zhuo2026streaming}, Depth Anything~3~\citep{lin2026depthanything3}, VGGT-$\Omega$~\citep{wang2026vggt}, G$^2$VLM~\citep{hu2026g2vlm}, and SPARGen~\citep{quan2026spargen}. For NVS task, we compare BAGEL~\citep{deng2025bagel}, MotionCtrl~\citep{wang2024motionctrl}, CameraCtrl~\citep{he2024cameractrl}, ViewCrafter~\citep{yu2024viewcrafter}, See3D~\citep{ma2025you}, IDESplat~\citep{long2026idesplat}, GEN3C~\citep{ren2025gen3c}, Voyager~\citep{huang2025voyager}, PE-Field~\citep{bai2026positional}, SEVA~\citep{zhou2025stable} and MetaView~\citep{cai2026metaview}.

\vspace{-6pt}
\subsection{Spatial Perception and Reasoning}


\begin{wraptable}{r}{0.4\textwidth}
\vspace{-25pt}
\centering
\caption{Open-ended 3D scene question answering on ScanQA and SQA3D.}
\label{tab:scene-qa-results}
\scriptsize
\resizebox{\linewidth}{!}{%
\begin{tabular}{lcccc}
\toprule
\multirow{2}{*}{\raisebox{-2.5pt}[0pt][0pt]{Model}}
& \multicolumn{3}{c}{ScanQA}
& \multicolumn{1}{c}{SQA3D} \\
\cmidrule(lr){2-4}\cmidrule(lr){5-5}
& EM $\uparrow$
& BLEU-4 $\uparrow$
& CIDEr $\uparrow$
& EM $\uparrow$ \\
\midrule

\multicolumn{5}{l}{\emph{General VLMs}} \\
GPT-4o
& -- & -- & 72.2 & 47.8 \\
Qwen3-VL-8B
& 28.2 & -- & 80.5 & 51.1 \\

\midrule
\multicolumn{5}{l}{\emph{Spatially Specialized Models}} \\
Spatial-MLLM-4B
& -- & 14.8 & 91.8 & 55.9 \\
Chat-Scene
& -- & 18.4 & 93.5 & 55.8 \\
BridgeQA
& \underline{31.3} & \textbf{24.1} & 83.8 & 52.9 \\
Text-Scene
& 24.6 & -- & 91.3 & 61.2 \\
GPT4Scene-HDM
& -- & 15.5 & 96.3 & 59.4 \\
SpaR3D-MoE
& 30.4 & 17.1 & 101.5 & 58.3 \\
Video-3D LLM
& 30.1 & 16.2 & 102.1 & 58.6 \\
LEO
& 21.5 & 13.2 & 101.4 & 50.0 \\
GeoVR
& -- & 15.3 & 103.3 & \underline{61.4} \\
Reg3D
& 30.3 & 18.3 & \underline{104.7} & 60.0 \\

\midrule
\multicolumn{5}{l}{\emph{Multi-capability Models}} \\
BAGEL & 4.8 & 1.2 & 30.3 & 46.8 \\
UniUGG
& 24.4 & 12.1 & 85.6 & 51.3 \\
VLM-3R
& -- & 15.5 & 101.9 & 60.7 \\
Omni-View
& 29.5 & 16.2 & 103.0 & 59.2 \\
\rowcolor[gray]{0.93}
\textbf{TinkerCube}
& \textbf{31.5}
& \underline{19.5}
& \textbf{113.4}
& \textbf{61.5} \\
\bottomrule
\end{tabular}%
}
\vspace{-3pt}
\end{wraptable}

Tables~\ref{tab:spatial-image-results} and~\ref{tab:scene-qa-results} show consistent gains across discriminative and open-ended reasoning. TinkerCube leads SPAR, ViewSpatial, and VSI-Bench while remaining competitive with substantially larger VLMs on BLINK, indicating that geometry-aware adaptation preserves semantic perception. Its ViewSpatial gains across camera- and object-centric relations, together with strong video reasoning on VSI-Bench, support GAR's role-specific camera and register tokens for viewpoint alignment and cross-view memory. Leading results on ScanQA and SQA3D further extend this advantage to free-form answers. The consistent pattern across static images, multi-view inputs, videos, and free-form responses suggests that GAR learns transferable spatial organization rather than relying on benchmark-specific answer priors or isolated geometric cues. This breadth also indicates that geometric supervision complements, rather than displaces, the backbone's visual and linguistic representations across task formats. These gains remain coherent across evaluation protocols. Overall, 2D tokens preserve semantic evidence, spatial tokens contribute view-consistent structure, and their shared language context enables query-dependent interaction.

\vspace{-6pt}
\subsection{3D Geometry Prediction}

\begin{wraptable}{r}{0.40\textwidth}
\vspace{-30pt}
\centering
\caption{Depth estimation on MPI Sintel and NYU Depth V2. AbsRel/Rel report relative depth error, and $\delta_{1.25}$ reports threshold accuracy.}
\label{tab:depth-results}

\small
\setlength{\tabcolsep}{9.0pt}
\renewcommand{\arraystretch}{1.0}

\resizebox{\linewidth}{!}{%
\begin{tabular}{lcccc}
\toprule
\multirow[c]{2}{*}{Model}
& \multicolumn{2}{c}{MPI Sintel}
& \multicolumn{2}{c}{NYU Depth V2} \\
\cmidrule(lr){2-3}\cmidrule(lr){4-5}
& AbsRel $\downarrow$
& $\delta_{1.25}$ $\uparrow$
& Rel $\downarrow$
& $\delta_{1.25}$ $\uparrow$ \\
\midrule

\multicolumn{5}{l}{\emph{Depth and Reconstruction Models}} \\
FLARE   & 0.729 & 0.336 & 0.089 & 0.898 \\
Fast3R  & 0.638 & 0.422 & 0.093 & 0.898 \\
Spann3R & 0.470 & 0.539 & 0.122 & 0.849 \\
DUSt3R  & 0.488 & 0.532 & 0.081 & 0.909 \\
MonST3R & 0.399 & 0.519 & 0.094 & 0.887 \\
CUT3R   & 0.418 & 0.520 & 0.081 & 0.914 \\
MASt3R  & 0.340 & 0.604 & 0.129 & 0.849 \\
Point3R & 0.395 & 0.568 & 0.078 & 0.923 \\
$\pi^3$
& \underline{0.233}
& \underline{0.664}
& \textbf{0.054}
& \textbf{0.956} \\

\midrule
\multicolumn{5}{l}{\emph{Multi-capability Models}} \\
SPARGen  & 0.257 & 0.674 & 0.071 & 0.935 \\
G$^2$VLM & 0.297 & 0.589 & 0.062 & \underline{0.954} \\
\rowcolor[gray]{0.93}
\textbf{TinkerCube}
& \textbf{0.209}
& \textbf{0.690}
& \underline{0.059}
& \underline{0.954} \\
\bottomrule
\end{tabular}%
}
\vspace{-10pt}
\end{wraptable}

Tables~\ref{tab:depth-results} and~\ref{tab:pointmap-results} demonstrate performance in target-view depth prediction and point-map reconstruction, while Table~\ref{tab:camera-results} confirms camera modeling. These gains indicate that progressive training transfers spatial representations across 3D tasks rather than optimizing isolated outputs. LCG training couples motion semantics with reference geometry through target tokens, while layerwise view modulation integrates pose, ray, and semantic supervision across the spatial encoder. Joint camera, depth, and cross-view objectives encourage these representations to encode viewpoint and surface structure, improving camera modeling, depth prediction, and point-map construction. This design allows each 3D objective to benefit from the geometric knowledge learned by the others, validating the effectiveness of progressive optimization and multimodal interaction. The resulting geometry provides structural conditions for downstream RGG rendering.

\begin{table}[h]
\begin{minipage}[t]{0.49\textwidth}
\vspace{0pt}
\centering
\setlength{\belowcaptionskip}{2pt}
\caption{Camera estimation on MPI Sintel and 7-Scenes. ATE measures trajectory error, and AUC summarizes pose accuracy across thresholds.}
\label{tab:camera-results}

\scriptsize
\setlength{\tabcolsep}{3.5pt}
\renewcommand{\arraystretch}{0.94}
\resizebox{\linewidth}{!}{%
\begin{tabular}{lccccc}
\toprule
\multirow[c]{2}{*}{\raisebox{-2.5pt}[0pt][0pt]{Model}}
& \multicolumn{3}{c}{MPI Sintel}
& \multicolumn{2}{c}{7-Scenes} \\
\cmidrule(lr){2-4}\cmidrule(lr){5-6}
& ATE $\downarrow$
& AUC@3 $\uparrow$
& AUC@30 $\uparrow$
& AUC@3 $\uparrow$
& AUC@30 $\uparrow$ \\
\midrule

MapAnything
& 0.202 & 2.9 & 31.6 & 5.8 & 61.4 \\
MonST3R
& 0.108 & 4.3 & 45.8 & 9.0 & 68.3 \\
CUT3R
& 0.213 & -- & -- & 6.5 & 71.8 \\
VGGT
& 0.167 & 15.0 & 50.0 & 10.9 & 74.4 \\
MegaSaM
& 0.074 & 22.5 & 58.3 & 10.6 & 71.8 \\
Fast3R
& 0.371 & -- & -- & 19.0 & 78.6 \\
$\pi^3$
& 0.074 & 14.8 & 53.5 & 13.3 & 77.0 \\
StreamVGGT
& 0.219 & -- & -- & 13.5 & 81.4 \\
Stream3R
& 0.213 & -- & -- & 13.1 & 82.1 \\

Depth Anything 3
& 0.128 & 16.2 & 52.7 & 27.8 & \underline{86.7} \\
VGGT-$\Omega$
& \underline{0.057}
& \underline{35.3}
& \underline{73.0}
& \underline{29.6}
& 83.1 \\
\rowcolor[gray]{0.93}
\textbf{TinkerCube}
& \textbf{0.043}
& \textbf{36.5}
& \textbf{75.4}
& \textbf{30.4}
& \textbf{86.9} \\
\bottomrule
\end{tabular}%
}
\end{minipage}
\hfill
\begin{minipage}[t]{0.49\textwidth}
\vspace{0pt}
\centering
\setlength{\belowcaptionskip}{2pt}
\caption{Point-map reconstruction on 7-Scenes and ETH3D. Accuracy measures surface error; completeness measures reference coverage.}
\label{tab:pointmap-results}

\scriptsize
\setlength{\tabcolsep}{11.3pt}
\renewcommand{\arraystretch}{1.005}
\resizebox{\linewidth}{!}{%
\begin{tabular}{lcccc}
\toprule
\multirow[c]{2}{*}{\raisebox{-2.5pt}[0pt][0pt]{Model}}
& \multicolumn{2}{c}{7-Scenes}
& \multicolumn{2}{c}{ETH3D} \\
\cmidrule(lr){2-3}\cmidrule(lr){4-5}
& Acc. $\downarrow$
& Comp. $\downarrow$
& Acc. $\downarrow$
& Comp. $\downarrow$ \\
\midrule

DUSt3R-GA
& 0.146 & 0.181 & 1.167 & 0.842 \\
Fast3R
& 0.040 & 0.056 & 0.832 & 0.978 \\
MASt3R
& 0.030 & 0.039 & 0.968 & 0.684 \\
Spann3R
& 0.298 & 0.205 & 0.465 & 0.472 \\
CUT3R
& 0.023 & 0.027 & 0.617 & 0.747 \\
FLARE
& \underline{0.019} & 0.026 & 0.464 & 0.664 \\
VGGT
& 0.022 & 0.026 & 0.280 & 0.305 \\
$\pi^3$
& \textbf{0.016}
& \textbf{0.022}
& \underline{0.194}
& \underline{0.210} \\

G$^2$VLM
& 0.062 & 0.031 & 0.539 & 0.355 \\
SPARGen
& 0.034 & 0.028 & 0.393 & 0.445 \\
\rowcolor[gray]{0.93}
\textbf{TinkerCube}
& 0.022
& \underline{0.025}
& \textbf{0.148}
& \textbf{0.142} \\
\bottomrule
\end{tabular}%
}
\end{minipage}
\end{table}

\subsection{Novel-View Synthesis}
\label{sec:nvs}

We evaluate NVS using cameras realized by LCG under a shared trajectory protocol. Table~\ref{tab:nvs-results} shows strong view synthesis on DL3DV and RealEstate10K. High photometric fidelity and structural similarity support faithful scene rendering under viewpoint changes. RGG connects these objectives through complementary conditions: target-aligned point-cloud rendering anchors scene layout, reference appearance preserves visual identity, and camera rays specify the observation direction. Coverage distinguishes supported projections from regions requiring generative rendering, allowing the generation expert to preserve geometric evidence while synthesizing newly visible content. This division of roles couples image fidelity with viewpoint-conditioned generation in a shared process. The cooperation generalizes across distinct scene distributions. Consistent gains over BAGEL across both datasets support the benefit of geometry-aware conditioning; matched-data fusion comparisons further demonstrate the value of coordinating projected structure, appearance, rays, and coverage through the proposed interfaces.

\begin{wraptable}{r}{0.50\textwidth}
\centering
\vspace{-20pt}
\caption{NVS on DL3DV and RealEstate10K under the shared 25-frame trajectory protocol. Image metrics evaluate visual fidelity.}
\label{tab:nvs-results}
\scriptsize
\setlength{\tabcolsep}{4.2pt}
\renewcommand{\arraystretch}{1.0}
\resizebox{\linewidth}{!}{%
\begin{tabular}{lrrrrrr}
\toprule
& \multicolumn{3}{c}{DL3DV} & \multicolumn{3}{c}{RealEstate10K} \\
\cmidrule(lr){2-4}\cmidrule(lr){5-7}
\raisebox{6.5pt}[0pt][0pt]{Model} & PSNR $\uparrow$ & LPIPS $\downarrow$ & SSIM $\uparrow$ &
PSNR $\uparrow$ & LPIPS $\downarrow$ & SSIM $\uparrow$ \\
\midrule
\multicolumn{7}{l}{\emph{Camera-conditioned Generation}} \\
MotionCtrl & 13.647 & 0.363 & 0.323 & 16.431 & 0.279 & 0.505 \\
CameraCtrl & 13.701 & 0.359 & 0.317 & 17.724 & 0.245 & 0.565 \\
ViewCrafter & 13.846 & 0.347 & 0.341 & 16.830 & 0.253 & 0.533 \\
See3D & 14.490 & 0.320 & 0.363 & 17.124 & 0.319 & 0.526 \\
\midrule
\multicolumn{7}{l}{\emph{Geometry-guided NVS}} \\
IDESplat & 14.599 & 0.307 & 0.401 & 17.464 & 0.229 & 0.572 \\
GEN3C & 15.202 & 0.344 & 0.366 & 18.037 & 0.221 & 0.587 \\
Voyager & 15.323 & 0.316 & 0.383 & 18.159 & 0.220 & 0.551 \\
PE-Field & 15.440 & 0.312 & 0.401 & 18.578 & 0.218 & 0.611 \\
SEVA & 15.674 & 0.285 & 0.397 & 18.825 & \underline{0.199} & 0.562 \\
MetaView & \underline{16.190} & \textbf{0.259} & \textbf{0.507} & \underline{19.339} & \textbf{0.198} & \underline{0.677} \\
\midrule
\multicolumn{7}{l}{\emph{Multi-capability Models}} \\
BAGEL & 12.488 & 0.430 & 0.298 & 14.378 & 0.380 & 0.498 \\
\rowcolor[gray]{0.93}
\textbf{TinkerCube} & \textbf{16.218} & \underline{0.263} & \underline{0.503} & \textbf{19.419} & 0.204 & \textbf{0.682} \\
\bottomrule
\end{tabular}}
\vspace{-8pt}
\end{wraptable}

\vspace{-3pt}
\subsection{Ablation Studies}
\label{sec:ablation}
\vspace{-4pt}

Tables~\ref{tab:ablation-training}--\ref{tab:ablation-rgg} show complementary gains from spatial alignment, target-geometry learning, and rendering-guided adaptation. Joint semantic--geometric optimization improves reasoning and instruction-conditioned camera accuracy, while Stage~3 translates geometric evidence into high-quality NVS. Removing successive stages primarily weakens their associated capabilities, while freezing stage-specific pathways reduces cross-task transfer. Retrained ablations further show the largest reasoning degradation when appearance or register tokens are removed, whereas target rendering provides RGG's strongest geometric anchor for synthesis. GAR's appearance, camera, and register tokens supply semantic identity, viewpoint, and cross-view structure. RGG combines target rendering with reference appearance, rays, and coverage to support faithful, camera-aligned synthesis. These trends persist across all evaluated task families. The matched-data comparisons further support geometry-aware interaction beyond spatial instruction adaptation alone.

\begin{table}[h]
\vspace{-12pt}
\begin{minipage}[t]{0.49\textwidth}
\vspace{0pt}
\centering
\setlength{\belowcaptionskip}{3pt}
\caption{Ablation of progressive stages. S1/S2/S3 denote spatial alignment, target geometry, and NVS training; VS, AUC30, and PSNR correspond to ViewSpatial, Sintel, and DL3DV.}
\label{tab:ablation-training}
\scriptsize
\setlength{\tabcolsep}{5.0pt}
\renewcommand{\arraystretch}{0.950}
\resizebox{\linewidth}{!}{%
\begin{tabular}{cccrrrr}
\toprule
\shortstack{S1\\Align.} & \shortstack{S2\\Geom.} &
\shortstack{S3\\NVS} & \raisebox{3.5pt}[0pt][0pt]{SPAR $\uparrow$} & \shortstack{VS\\Overall $\uparrow$} &
\shortstack{Sintel\\AUC30 $\uparrow$} & \shortstack{DL3DV\\PSNR $\uparrow$} \\
\midrule
$\checkmark$ & $\checkmark$ & $\checkmark$ & \textbf{65.6} & \textbf{56.2} & \textbf{75.4} & \textbf{16.218} \\
$\checkmark$ & $\checkmark$ & $\times$ & 65.6 & 56.2 & 75.4 & 13.440 \\
$\checkmark$ & $\times$ & $\times$ & 60.4 & 52.7 & 8.0 & 12.039 \\
$\times$ & $\times$ & $\times$ & 39.3 & 41.9 & 6.3 & 12.488 \\
\bottomrule
\end{tabular}}
\end{minipage}
\hfill
\begin{minipage}[t]{0.49\textwidth}
\vspace{0pt}
\centering
\setlength{\belowcaptionskip}{3pt}
\caption{Ablation of stage-specific trainable modules. UND, GEO, and COND denote the understanding expert, geometry path, and conditioning modules; metrics follow Table~\ref{tab:ablation-training}.}
\label{tab:ablation-freezing}
\scriptsize
\setlength{\tabcolsep}{6.0pt}
\renewcommand{\arraystretch}{1.00}
\resizebox{\linewidth}{!}{%
\begin{tabular}{ccccrrrr}
\toprule
\shortstack{S1\\UND}
& \shortstack{S2\\UND}
& \shortstack{S2\\GEO}
& \shortstack{S3\\COND}
& \raisebox{3.5pt}[0pt][0pt]{SPAR $\uparrow$}
& \shortstack{VS\\Overall $\uparrow$}
& \shortstack{Sintel\\AUC30 $\uparrow$}
& \shortstack{DL3DV\\PSNR $\uparrow$} \\
\midrule
$\checkmark$ & $\checkmark$ & $\checkmark$ & $\checkmark$ & \textbf{65.6} & \textbf{56.2} & \textbf{75.4} & \textbf{16.218} \\
$\times$ & $\checkmark$ & -- & -- & 43.5 & 44.1 & -- & -- \\
$\checkmark$ & $\times$ & $\checkmark$ & -- & 60.4 & 52.7 & 66.5 & -- \\
$\checkmark$ & $\checkmark$ & $\times$ & -- & 63.7 & 55.8 & 49.7 & -- \\
$\checkmark$ & $\checkmark$ & $\checkmark$ & $\times$ & 65.6 & 56.1 & 75.4 & 15.363 \\
\bottomrule
\end{tabular}}
\end{minipage}
\end{table}

\begin{table}[h]
\vspace{-20pt}
\begin{minipage}[t]{0.49\textwidth}
\vspace{0pt}
\centering
\setlength{\belowcaptionskip}{3pt}
\caption{Retrained component ablation of GAR.}
\label{tab:ablation-gar}
\scriptsize
\setlength{\tabcolsep}{2.8pt}
\renewcommand{\arraystretch}{0.96}
\resizebox{\linewidth}{!}{%
\begin{tabular}{ccccrrrr}
\toprule
\shortstack{Scene\\Token} & \shortstack{Camera\\Token} & \shortstack{Register\\Tokens} &
\shortstack{2D Appearance\\Tokens} & \raisebox{3.5pt}[0pt][0pt]{SPAR $\uparrow$} & \shortstack{ViewSpatial\\Overall $\uparrow$} &
\shortstack{SQA3D\\EM $\uparrow$} & \raisebox{3.5pt}[0pt][0pt]{VSI-Bench $\uparrow$} \\
\midrule
$\checkmark$ & $\checkmark$ & $\checkmark$ & $\checkmark$ & \textbf{65.6} & \textbf{56.2} & \textbf{61.5} & \textbf{61.4} \\
$\times$ & $\checkmark$ & $\checkmark$ & $\checkmark$ & 62.4 & 55.6 & 58.7 & 59.7 \\
$\checkmark$ & $\times$ & $\checkmark$ & $\checkmark$ & 61.5 & 53.8 & 56.5 & 57.6 \\
$\checkmark$ & $\checkmark$ & $\times$ & $\checkmark$ & 56.7 & 49.7 & 52.1 & 53.0 \\
$\checkmark$ & $\checkmark$ & $\checkmark$ & $\times$ & 33.4 & 28.4 & 4.3 & 27.5 \\
\bottomrule
\end{tabular}}
\end{minipage}
\hfill
\begin{minipage}[t]{0.49\textwidth}
\vspace{0pt}
\centering
\setlength{\belowcaptionskip}{3pt}
\caption{Retrained component ablation of RGG.}
\label{tab:ablation-rgg}
\scriptsize
\setlength{\tabcolsep}{6.0pt}
\renewcommand{\arraystretch}{0.90}
\resizebox{\linewidth}{!}{%
\begin{tabular}{ccccrrr}
\toprule
\shortstack{Target\\Render} & \shortstack{Re-rendered\\Ref. Cache} &
\shortstack{Camera\\Ray} & \shortstack{Local\\Coverage} & \shortstack{\raisebox{3.5pt}[0pt][0pt]{PSNR $\uparrow$}} &
\shortstack{\raisebox{3.5pt}[0pt][0pt]{LPIPS $\downarrow$}} & \shortstack{\raisebox{3.5pt}[0pt][0pt]{SSIM $\uparrow$}} \\
\midrule
$\checkmark$ & $\checkmark$ & $\checkmark$ & $\checkmark$ & \textbf{16.218} & \textbf{0.263} & \textbf{0.503} \\
$\times$ & $\checkmark$ & $\checkmark$ & $\checkmark$ & 12.230 & 0.456 & 0.273 \\
$\checkmark$ & $\times$ & $\checkmark$ & $\checkmark$ & 15.025 & 0.311 & 0.449 \\
$\checkmark$ & $\checkmark$ & $\times$ & $\checkmark$ & 15.592 & 0.279 & 0.487 \\
$\checkmark$ & $\checkmark$ & $\checkmark$ & $\times$ & 15.472 & 0.284 & 0.473 \\
\bottomrule
\end{tabular}}
\end{minipage}
\end{table}

\vspace{-12pt}
\section{Conclusion}
\vspace{-5pt}


We presented TinkerCube, integrating spatial reasoning, 3D geometry prediction, and controllable novel-view synthesis. Geometry grounds reasoning, language directs camera and structure prediction, and rendering guides generation. Three-stage training coordinates these capabilities, while results validate multimodal training and 2D--3D interaction for scene understanding and exploration.


\bibliography{iclr2027_conference}
\bibliographystyle{iclr2027_conference}

\end{document}